\documentclass[11pt]{article}
\usepackage[letterpaper,margin=1in]{geometry}
\usepackage{amsmath,amssymb,booktabs,graphicx,xcolor}
\usepackage[hidelinks]{hyperref}
\newcommand{\QoL}{QoL\_Stress}
\newcommand{\Fone}{macro-F1}

\begin{document}
\begin{center}
{\sffamily\bfseries\LARGE Reliability-Aware Neuro-Fuzzy Learning for\\
Multimodal Physiological Signals\\
Under Sensor Failure\par}
\vspace{10pt}
{\large\bfseries Ubaida Fatima}\\[3pt]
Department of Mathematics, NED University of Engineering \& Technology\\
Karachi, Pakistan\\
\texttt{ubaida@neduet.edu.pk}
\end{center}
\begin{abstract}
How often can fuzzy machine learning change an affect prediction when wearable sensors fail? We analyzed 1,060 windows from 15 WESAD participants using electrocardiography, electrodermal activity, respiration and electromyography. A conditional gate combined two representations of these four signals. One branch encoded 20 physiological descriptors as 100 adaptive Gaussian memberships. The other learned 64 convolutional features from wavelet scalograms. We trained it on participant-level out-of-fold predictions using 105 inner training sets and evaluated intact, missing-sensor and noisy recordings. A margin bound identified 8,019 of 9,540 window--condition cases (84.06\%) in which no permissible gate setting could change the equal-fusion decision. The fitted gate changed 210 decisions, correcting 97 errors and introducing 81. Mean participant macro-F1 was .63319 versus .63241 for equal fusion (difference .00078, paired 95\% bootstrap interval $[-.00401,.00570]$, two-sided $p=.765$). A separate binary ECG--EDA adaptation attained 55.32\% balanced accuracy in 47 paired participants from \QoL. The results identify two limits on reliability weighting. Most decisions were insensitive to the permissible weights, and among the remaining cases the learned rule did not consistently favor the more accurate representation.
\end{abstract}

\section{Introduction}
A disconnected chest electrode removes information from every representation derived from that electrode. A fusion algorithm that compares a waveform image with handcrafted features can therefore face two confident predictions based on the same faulty measurement. Even when the predictions disagree, recognizing disagreement does not establish which prediction deserves more weight. This distinction matters when reliability scores are used to decide whether to issue, revise or withhold an affect label.

WESAD provides synchronized wearable recordings under laboratory conditions \cite{schmidt,uci}. Its small participant count makes participant separation essential. A second problem arises when a fusion rule learns from branch predictions on the same people used to train those branches. Such scores can overstate the confidence available for a new wearer. Following the logic of stacked generalization \cite{wolpert}, we separate the participants used to generate training predictions from the participants receiving those predictions.

We apply fuzzy machine learning at three stages. Membership functions encode the magnitude of physiological features. A second rule system scores sensor quality. Finally, a learned monotone rule combines predictions from the fuzzy features and the time--frequency images. We derive a margin test that identifies which decisions this final rule can change, then measure how often the fitted rule corrects errors in those cases.

We ask three questions. First, does a gate trained on predictions for unseen participants improve classification relative to simple averaging? Second, when can the gate actually change the winning class, and how often does it repair an error? Third, how much evidence about transfer can be obtained from an independent dataset with a different measurement protocol? We address the first two questions using three laboratory conditions in WESAD. The third uses a separate two-sensor model because the target recordings do not support the original representation. The study is exploratory. Previous development used the same cohorts.

\section{Related work}
\paragraph{Wearable stress and sensor loss.}
Pillai et al. benchmarked missing sensors on WESAD with conventional classifiers and deep models \cite{pillai}. Their chest configuration includes temperature, whereas ours includes electromyography. Lu combined wrist classifiers with validation-dependent weights that are renormalized over the remaining sensors \cite{lu}. Singh et al. studied uncertainty and reliability weighting for WESAD using decisions from individual modalities \cite{singh}. These studies establish the relevance of sensor-level aggregation. We examine a different decision, namely how much to trust two representations of the same available sensors. Published scores from other sensor sets and tasks cannot be treated as matched baselines.

\paragraph{Fuzzy and neural representations.}
Adaptive fuzzy inference provides a way to learn interpretable mappings from data \cite{jang}. Charbonnier et al. used fuzzy indices to combine physiological evidence for stress \cite{charb}. Fatima and Khushal used fuzzy weighting to reduce the number of predictors in vaccine and COVID-19 datasets before classification \cite{epifuzzy}. Ali and Fatima grouped four clinically related features into each fuzzy predictor for disease classification \cite{fourfusion}. In a separate study of student performance, Fatima compared three- and four-valued representations in a quantum learning framework \cite{quantfuzzy}. These studies illustrate how fuzzy encoding can change the information a classifier receives.

The present study separates feature encoding from decision fusion. We retain each of the 20 descriptors as a distinct group of five memberships. We then combine the class probabilities from this branch with those from a convolutional model. This separation lets us ask whether changing the fusion weight can alter a prediction while both representations remain fixed.

Multiresolution architectures also use time--frequency structure for multivariate prediction \cite{multiwave}. Our visual input is a numerical wavelet power map. The neural network learns local features of this map, while the fuzzy branch encodes scalar descriptors. Interpretability is confined to the membership functions, quality rules and combination weights. It does not extend to individual convolutional features.

\paragraph{Disagreement and abstention.}
CoRiM optimizes fusion using predictive uncertainty and conflict \cite{corim}. Moon et al. investigate whether quality estimates influence multimodal decisions and emphasize the importance of interventions on reliability \cite{moon}. Our refitted ablations quantify how a system trained without a particular input behaves. They do not isolate a causal effect of changing that input in a fixed system. Following the distinction between coverage and risk in selective classification \cite{select}, we separate rejection from classification and report the population retained.

\section{Datasets and signal extraction}
\subsection{WESAD stress protocol and window selection}
The Wearable Stress and Affect Detection dataset (WESAD) provides synchronized physiological measurements and experimental labels \cite{schmidt,uci}. The baseline period involved neutral reading. The Trier Social Stress Test used public speaking and mental arithmetic, and the amusement condition involved humorous video clips. We selected four channels from the chest device for all 15 participants. The wrist recordings, temperature and accelerometry were excluded. The inputs were electrocardiography (ECG), electrodermal activity (EDA), respiration and electromyography (EMG) sampled at 700 Hz. We aligned each channel to the same sample indices and retained 30-s windows with a single eligible condition. A window comprises $4\times21{,}000$ measurements. The stride was 21,000 samples, so adjacent windows did not overlap. The procedure yielded 572 baseline, 317 stress and 171 amusement examples. We excluded meditation, transitions and ignored labels. The target is the experimental condition. The labels do not establish a clinical diagnosis or a person's subjective experience.

We applied second-order Butterworth designs in forward and reverse directions separately within windows, using three seconds of odd extension at each end. Passbands were 0.5--40 Hz for ECG, 0.1--1 Hz for respiration and 20--250 Hz for EMG. EDA used a 5 Hz low-pass filter. No temporal information from adjacent test windows was required. The bidirectional filter requires a buffered window.

\subsection{\QoL{} stress protocol and eligibility}
The \QoL{} dataset (version 1.1.0) contains Fitbit Charge 6 recordings from 66 adults \cite{qol,physio}. A guided relaxation video preceded the stress tasks, which included Geometry Dash and the Stroop Color Test. A single-lead ECG and a separate EDA scan followed each phase. The public files contain 132 ECG scans and 124 EDA scans. We used the experimental phase labels and excluded demographics, questionnaire responses and device-generated stress indicators from the predictors.

We parsed the ECG waveform field in \texttt{ecg.csv} and selected valid skin conductance readings from \texttt{eda.csv}. We joined the scans by participant and phase. Sixty people had both scans in both phases before ECG screening. Forty-seven retained both usable channels in both phases. Table~\ref{tab:cohorts} distinguishes these phase pairs from the simultaneous WESAD recordings. Only WESAD supplied images for the convolutional neural network (CNN).

\begin{table}[htbp]
\centering\small
\caption{Analysis populations and model inputs. The first two rows reuse the same 15 participants.}\label{tab:cohorts}
\begin{tabular}{@{}p{.23\linewidth}p{.31\linewidth}p{.38\linewidth}@{}}\toprule
Analysis & Observations & Representation and target\\\midrule
WESAD primary & 1,060 synchronized windows & Four signals, fuzzy features and scalograms. Baseline, stress or amusement.\\
WESAD transfer training & 889 baseline or stress windows, 887 complete & Three ECG and three EDA features. Baseline or stress.\\
\QoL{} transfer test & 94 paired records from 47 people. All 132 records used for coverage. & The same six features from separate scans. Relaxation or stress phase.\\\bottomrule
\end{tabular}
\end{table}

\subsection{Evaluation conditions}
Each window contributed an intact case, four individual channel removals, three white-noise conditions (20, 10 and 0 dB) and one band-limited noise condition (10 dB). Removal set both standardized feature blocks for that sensor to zero. For noise we centered Gaussian draws within channel and window and scaled them to the channel standard deviation times $10^{-\mathrm{SNR}/20}$. We reused draws across white-noise levels. For band-limited noise we filtered the draws using the corresponding channel design before rescaling. We recomputed features, maps and quality after waveform perturbation. These are simulated post-filter faults.

A tenth condition held every channel at its preceding sample between 12.5 and 17.5 s. This condition tests rejection under a common failure. We exclude it from the nine-condition classification average because no decisions were issued. The conditions share 1,060 windows and provide repeated comparisons within 15 people.

\section{Multimodal feature extraction and neuro-fuzzy fusion}
Each WESAD window follows two paths. The numerical path maps 20 descriptors to five memberships each. The visual path maps four waveforms to four single-channel time--frequency images, then to 16 learned values per sensor. Separate logistic heads convert the resulting 100 and 64 values into probabilities for the same three classes. The gate combines these probabilities. The images are derived from the four biosignals and supply no independent camera measurements.
\subsection{Physiological feature branch}
Table~\ref{tab:features} lists the 20 descriptors. ECG candidates came from a 5--22 Hz energy envelope with a minimum separation of 280 ms. We refined peaks within 80 ms and retained RR intervals of 0.30--1.80 s, excluding deviations above 30\% of the median when at least four intervals passed the initial screen. We withheld ECG estimates if fewer than ten intervals survived, fewer than 80\% were usable or the median template correlation fell below .8. Forty feature entries were missing across the full feature matrix. Training medians supplied temporary values and unavailable membership blocks were suppressed after standardization.
\begin{table}[htbp]
\centering\small
\caption{Physiological descriptors in each 30-s window. RR denotes an interbeat interval. The descriptors are short-window proxies.}\label{tab:features}
\begin{tabular}{@{}lp{.75\linewidth}@{}}\toprule
Sensor & Features \\ \midrule
ECG (4) & Heart rate, median RR, RR standard deviation and root mean square of successive RR differences.\\
EDA (6) & Mean, standard deviation, slope, residual root mean square, peak count and total prominence after a four-second local baseline.\\
Respiration (5) & Rate, interval standard deviation, 95th minus 5th percentile, root mean square and dominant frequency.\\
EMG (5) & Root mean square, mean absolute value, waveform length, median frequency and mean frequency.\\\bottomrule
\end{tabular}
\end{table}

For EDA we subtracted a four-second moving average and counted residual peaks at least one second apart with prominence at least .05 in the source units. We excluded the first and last seconds from peak selection. For respiration we required a one-second minimum spacing and prominence of at least one quarter of the 90\% amplitude range. We estimated breaths per minute as 60 divided by the median interpeak interval in seconds when at least three intervals were available. We estimated dominant respiratory frequency over 0.1--1 Hz using the full window. For EMG we estimated spectral power by Welch's method using 1,400-sample segments with 700-sample overlap and retained 20--250 Hz.

For feature $j$, let $z_j$ be the training-range normalized value clipped to $[0,1]$. Its membership in ordered state $k=0,\ldots,4$ is
\begin{equation}
 m_{jk}=\frac{\exp[-(z_j-c_{jk})^2/(2s_j^2)]}
 {\sum_{l=0}^4\exp[-(z_j-c_{jl})^2/(2s_j^2)]}.
\end{equation}
The endpoints are 0 and 1. The three interior centers may move by at most .10 from .25, .50 and .75, preserving order. Widths start at .18 and remain in $[.08,.35]$. We fitted centers, widths and an auxiliary multinomial head by L-BFGS-B on mean log loss plus $\|W\|_F^2/(2n)$ and $.005$ times the squared displacement of membership parameters. The final branch uses a new class-balanced logistic head on the standardized 100 memberships. Both final branch heads use $L_2$ regularization with inverse strength $C=.01$.

\subsection{Scalogram branch}
We subtracted each channel mean and used polyphase resampling at the rates in Table~\ref{tab:maps}. We reflected each trace at its ends before applying a positive-frequency Morlet continuous wavelet transform (CWT) with angular parameter 6. At each of 64 logarithmically spaced frequencies, we averaged the squared magnitude of the coefficients over 200 successive time bins of 150 ms each. For frequency $f$ and bin $I_b$ the image value was
\begin{equation}
 S(f,b)=10\log_{10}\!\left(\max\left\{10^{-18},
 \frac{1}{|I_b|}\sum_{t\in I_b}|W(f,t)|^2\right\}\right),
\end{equation}
where $W$ is the complex wavelet coefficient. We averaged nonoverlapping $4\times5$ blocks of $S$ and excluded blocks touching the region within $\sqrt{2}$ wavelet scales of either edge. We standardized valid pixels using training statistics for each channel and set masked pixels to zero. The CNN received a $4\times16\times40$ numerical tensor. Color rendering was solely for visualization.

\begin{table}[htbp]
\centering\small
\caption{WESAD channel settings. The recording rate was 700 Hz throughout. The CWT rate applies only to image generation. The last column counts retained pixels in each pooled map.}\label{tab:maps}
\begin{tabular}{@{}lrrrr@{}}\toprule
Signal & Filter (Hz) & CWT rate (Hz) & CWT band (Hz) & Valid pixels\\\midrule
ECG & 0.5--40 & 200 & 0.5--40 & 590/640\\
EDA & low-pass 5 & 20 & 0.15--5 & 506/640\\
Respiration & 0.1--1 & 20 & 0.15--1 & 442/640\\
EMG & 20--250 & 700 & 20--250 & 608/640\\\bottomrule
\end{tabular}
\end{table}

\begin{figure}[htbp]
\centering\includegraphics[width=\linewidth]{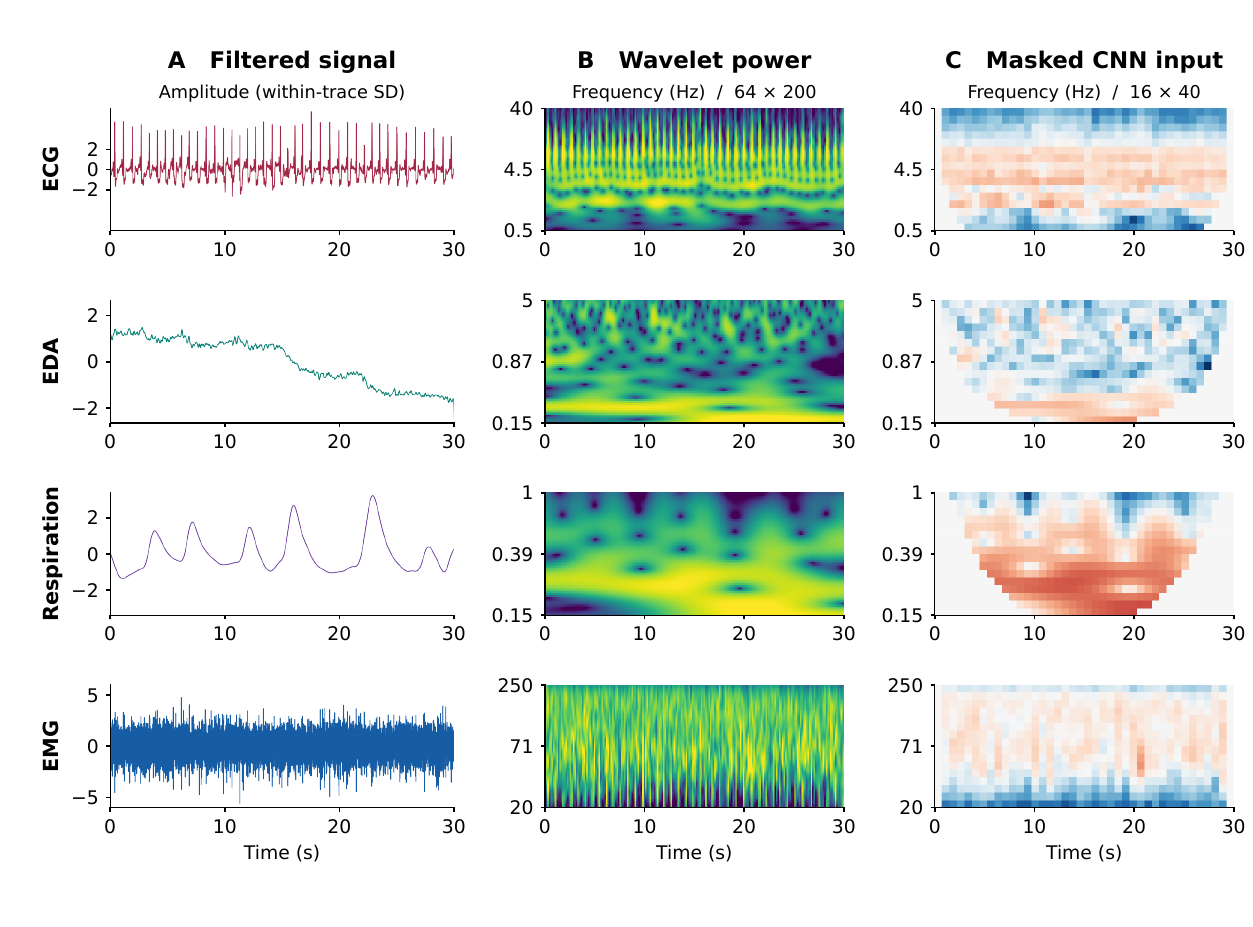}
\caption{From synchronized signals to CNN inputs. A shows mean-centered waveforms in within-window standard deviations for display. B shows log power on a logarithmic frequency axis, with yellow representing higher power and dark purple lower power and contrast set separately to each map's 2nd and 98th percentiles. C shows pooled maps standardized using the S2 training fold, displayed from $-2.5$ (blue) to $+2.5$ (red). Masked edges have value zero (near white).}\label{fig:signals}
\end{figure}

Figure~\ref{fig:signals} follows the first eligible stress window of WESAD participant S2. The ECG shows repeated beats, whereas respiration varies over several seconds. The low frequencies of respiration require longer wavelets and therefore lose more edge pixels. The central and right columns show the same window at two resolutions.

Independent channel kernels applied $4\times4$ convolutions with stride four and eight outputs, followed by $4\times1$ kernels spanning the remaining frequency axis with 16 outputs. Each layer used rectified linear units. Temporal averaging produced 16 features per sensor. We trained a joint three-class linear head with dropout .25, class-balanced cross-entropy and AdamW for 20 epochs (batch size 128, learning rate .003, weight decay .001, seed 42). The final visual logistic head used the 64 standardized pre-dropout features.

\subsection{Sensor quality}
Let $L$ be the longest identical run, $C_r$ the fraction of samples at either extremum, $D$ the minimum divided by the median of half-second root mean square first differences and $R$ the ratio of root mean square second to first differences. We set the reference values $L_0,C_0,R_0$ at the 99.5th training percentiles and $D_0$ at the 0.5th percentile separately by sensor. With $[\cdot]$ denoting clipping to the unit interval, define
\begin{align}
 a&=\left[\frac{L-L_0}{3501-L_0}\right],&
 b&=\left[\frac{C_r-C_0}{.05-C_0}\right],\\
 c&=\left[\frac{D_0-D}{D_0-.0001}\right],&
 r&=\left[\frac{R-R_0}{\max(.05,.2R_0)}\right].
\end{align}
Set $s=\max(a,b,c)$ and $\mu_i(t)=\max(0,1-4|t-i/4|)$. For a finite trace, the zero-order Sugeno quality score is
\begin{equation}
 \rho=\sum_{i,j=0}^4\mu_i(s)\mu_j(r) A_i B_j,
\quad A=(1,.85,.60,.20,0),\quad B=(1,.95,.85,.70,.50).
\end{equation}
Nonfinite traces receive zero. The fixed rule profiles give a bounded, nonincreasing response to each severity. Average quality $q$ uses the available channels only. With no channels or $q=0$ the system abstains. A missing channel therefore need not reduce $q$ if the remaining traces are intact.

\subsection{A bounded gate with ordered consequents}
Let $F,V$ be the fuzzy and visual class distributions, $M=(F+V)/2$ and $H$ the Shannon entropy in nats. We use relative confidence $x$ and normalized Jensen--Shannon divergence $J$,
\begin{equation}
 x=\tfrac12+\frac{H(V)-H(F)}{2\log 3},\qquad
 J=\frac{H(M)-[H(F)+H(V)]/2}{\log 2}.
\end{equation}
Both lie in $[0,1]$. A large $x$ indicates a sharper fuzzy distribution. We interpolate five consequents $t_i$ at knots consisting of 0, three training quartiles of $x$ and 1. Let $b_i(x)$ be the piecewise linear interpolant equal to one at knot $i$ and zero at the other knots. Then
\begin{align}
 u(x)&=\sum_{i=0}^4 t_i b_i(x),\qquad .02\le t_0\le\cdots\le t_4\le .98,\\
 w&=\tfrac12+q\frac{J}{J+.10}\left(u(x)-\tfrac12\right),\qquad P=wF+(1-w)V.\label{eq:gate}
\end{align}
For fixed quality and disagreement, $w$ is nondecreasing in $x$. Quality and disagreement control how far the rule moves from averaging. Only $u$ determines the direction. Consequently, low quality attenuates a proposed change but cannot independently identify a faulty representation.

We optimized the five consequents by sequential least squares programming, starting at .5, with participant-balanced weights $\alpha_i$ summing to one,
\begin{equation}
 \min_t\ -\sum_i\alpha_i\log P_{i,y_i}(t)+
 \frac{.01}{5}\sum_{j=0}^4(t_j-.5)^2 .
\end{equation}
With branch outputs and knots fixed, each true-class probability is affine in $t$ and positive for softmax inputs. Negative log is convex and the penalty strictly convex. The feasible set is compact and convex, so the gate fit has a unique minimizer. This argument does not cover the neural training problem.

\subsection{When can a prediction change?}
\textbf{Proposition.} Let $k$ be the unique winning class of $M$, $d=F-V$, and $A=.48qJ/(J+.10)$. If
\begin{equation}
 M_k-M_l>A|d_k-d_l|\quad\text{for every }l\ne k,\label{eq:cert}
\end{equation}
all feasible gate consequents preserve class $k$ on that accepted input.

\textit{Proof.} Write $P=M+(w-.5)d$. Equation~\eqref{eq:gate} gives $|w-.5|\le A$. Thus $P_k-P_l\ge M_k-M_l-A|d_k-d_l|>0$ for every competitor. Conversely, if a strict inequality fails, a constant feasible rule at one of the two endpoint weights can create a tie or reversal for that competitor. This is an input-specific possibility, with no implication that the fitted rule chooses that endpoint. $\square$

For fixed knots let $L_u$ be the largest adjacent slope of $u$. The derivative of $J/(J+.10)$ is at most 10. The product rule for finite differences and the triangle inequality give
\begin{align}
 |\Delta w|&\le L_u|\Delta x|+.48|\Delta q|+4.8|\Delta J|,\\
 \|P'-P\|_1&\le \max(\|F'-F\|_1,\|V'-V\|_1)+|\Delta w|\,\|F-V\|_1 .
\end{align}
The second inequality follows by expanding around $w'$ for the branch changes. These bounds concern distributions and gate inputs conditional on acceptance. They do not certify raw waveform perturbations or continuity of the rejection decision.

\section{Evaluation protocol}

\subsection{Cross-fitting by participant}
For each outer participant $s$, we retained the previously fitted branch models trained on the other 14 participants for final inference. To train the gate, we excluded a second participant $h$ and refitted the entire supervised pipeline on the remaining 13. This included feature imputation, normalization, Gaussian memberships, map scaling, CNN, both logistic heads and quality calibration. The pooled wavelet maps were reusable because they were computed within individual windows. Each inner model predicted the windows of $h$ with all channels and with each single channel removed. The gate did not train on noise or freeze scenarios.

Excluding $s,h$ and excluding $h,s$ produces the same training set. We therefore used $\binom{15}{2}=105$ distinct inner model pairs to obtain 210 directed validation splits. Within each outer fold, only predictions for the 14 inner participants were used to determine knots and fit the gate. Every training window appeared once per mask. We assigned each participant the same total weight. Outer labels were used for evaluation only. This separation controls direct training overlap, while prior model development on WESAD still limits confirmatory inference.

\subsection{Comparisons and statistical analysis}
The principal reference is equal fusion. We also compared the original gate trained on in-sample branch predictions, a learned joint feature head with quality-dependent attenuation, and cross-fitted variants without the disagreement multiplier, without the quality multiplier, or trained on intact data alone. A fixed Gaussian equal-fusion comparator was available for eight conditions, excluding band-limited noise. We used matched conditions for that contrast. The fixed memberships have evenly spaced centers and width .18. The joint comparator fits a class-balanced multinomial head to concatenated blocks with eight learned attenuation slopes, one per sensor and representation. Its quality indicators use beat consistency, EDA flatness and steps, agreement between respiratory rate estimates, and EMG spectral and amplitude characteristics.

For every participant and condition we averaged F1 across the three classes, then averaged conditions and participants equally. We computed pointwise percentile intervals from 20,000 paired participant resamples and two-sided sign-flip tests using all $2^{15}$ sign assignments under symmetric participant differences. Overlapping training sets introduce dependence that these summaries do not eliminate. We applied Holm correction across seven classification contrasts and two retained-error contrasts. We separately counted changes in pooled decisions. These counts do not provide independent sample sizes.

For selective classification we ranked windows by $q\max_c P_c$ within each participant and condition, retaining $\lceil .8n\rceil$ windows with proportional allocation of ties. This retrospective ranking is a diagnostic. We also describe coverage at an exploratory fixed cutoff of .60. A complete freeze triggered mandatory rejection regardless of confidence.

\subsection{External validation protocol for the binary ECG--EDA model}
The independent \QoL{} v1.1.0 dataset \cite{qol,physio} provides separate ECG and EDA scans linked by participant and phase. We retained the earlier binary adaptation trained on WESAD baseline and stress. Its inputs are two fuzzy sensor predictions. Neither the CNN nor the four-channel gate was applied to the target data.

We resampled WESAD ECG to 250 Hz, retained 7,488 samples per trace in both cohorts and filtered at 5--22 Hz. We required at least ten plausible RR intervals, an 80\% valid fraction and five adjacent valid differences. ECG features were heart rate, RR standard deviation and root mean square of successive differences. We extracted six five-second EDA medians from WESAD. In the target data, we took the median at each distinct timestamp starting with the first valid reading and stopping at 30 s or a backward clock jump, whichever came first. This gave six timestamp groups per available scan without interpolation. Dividing by the within-record median and subtracting one gave relative values summarized by standard deviation, end-to-start change and mean absolute successive change.

The binary model standardized features by source medians and interquartile ranges, clipped to $[-8,8]$ and used Gaussian memberships of width .5 centered at source quantiles .05, .25, .50, .75 and .95. Each modality used a class-balanced logistic head. Its support score was $1/(1+d)$, where $d$ is the mean distance outside the source 2.5th--97.5th percentile intervals. With $r$ the ECG fraction of total support, ECG weight was $(1-g)r+gu(x)$, where $g=J/(J+.10)$ uses binary probabilities. We fitted the gate on inner held-out source predictions with equal participant--phase weights. The decision threshold was .5. A single available channel received all weight.

We analyzed 887 complete WESAD windows and 47 complete target pairs from 66 people. We kept both phases together for resampling. The two-sided exact comparison with equal fusion used participant differences in correct phase counts. The external family comprised nine model comparisons and two comparisons with chance. The target cohort had already been examined during harmonization. All transfer estimates are exploratory.

\subsection{Feature importance and gate parameter sensitivity}
We performed a post hoc analysis with all fitted models held fixed. Importance was the original held-out score minus the score after a specified intervention. A positive difference indicates that the model performed worse after the intervention. The score measures dependence of this model on the input, rather than the physiological cause of a stress response.

For each of the 20 WESAD descriptors, we set its five standardized membership values to zero on intact held-out windows. This removes its contribution to the fuzzy logits. We kept the waveform, CNN branch and signal quality unchanged, then recomputed the fuzzy probabilities, entropy, disagreement and gate. Separately, we measured the effect of removing a whole sensor from both branches using the four existing single-channel tests. Both comparisons use intact participant macro-F1 as the reference.

Across the nine evaluation conditions, we set $q=1$, replaced $J/(J+.10)$ by one, or replaced the constant .10 with .05 or .20, changing one factor at a time. We also fixed $w=.5$ to measure the effect of the entire gate. These interventions preserve the original knots and consequents, whereas the earlier ablations re-estimate the rule. We did not use these results to select a new parameter value.

For the binary analysis, we replaced one of the six target descriptors at a time by its WESAD training median and recomputed the sensor predictions, support scores and gate. We measured the drop in balanced accuracy across the 47 complete pairs. For all importance estimates, 20,000 paired bootstrap samples resampled participants and retained their associated conditions or phases. Intervals are pointwise and exploratory. Correlations can make individual features appear dispensable, and replacement can create atypical combinations.

\section{Results}
\subsection{Performance on held-out WESAD participants}
The cross-fitted gate achieved .63319 mean \Fone{} and .73155 accuracy. The corresponding equal-fusion scores were .63241 and .72992. The paired \Fone{} difference was .00078 (95\% interval $[-.00401,.00570]$, $p=.7654$). Six participants improved and nine declined. The change relative to the original gate was .00070 ($p=.8448$). All nine Holm-adjusted values were 1.00. These results do not establish equivalence.
\begin{table}[htbp]
\centering\small
\caption{Mean participant \Fone{} over the same held-out windows. Original uses in-sample branch predictions for gate training. The last three columns use cross-fitting. No $J$ and no $q$ denote separately refitted ablations.}\label{tab:out}
\begin{tabular}{@{}lrrrrr@{}}\toprule
Condition & Equal & Original & No $J$ & No $q$ & Full gate\\\midrule
Intact &.6965&.6921&.6969&.6976&.6976\\
ECG absent &.6870&.6935&.6857&.6899&.6888\\
EDA absent &.6206&.6161&.6164&.6240&.6240\\
Respiration absent &.5932&.5845&.5888&.5886&.5886\\
EMG absent &.6422&.6537&.6500&.6499&.6499\\
White noise, 20 dB &.6942&.6960&.7006&.6971&.6935\\
White noise, 10 dB &.6341&.6404&.6438&.6438&.6365\\
White noise, 0 dB &.5081&.5205&.5176&.5187&.5138\\
Band-limited noise, 10 dB &.6157&.5956&.6060&.6060&.6060\\\midrule
Mean &.63241&.63249&.63399&.63505&.63319\\\bottomrule
\end{tabular}
\end{table}

\begin{figure}[htbp]
\centering\includegraphics[width=.96\linewidth]{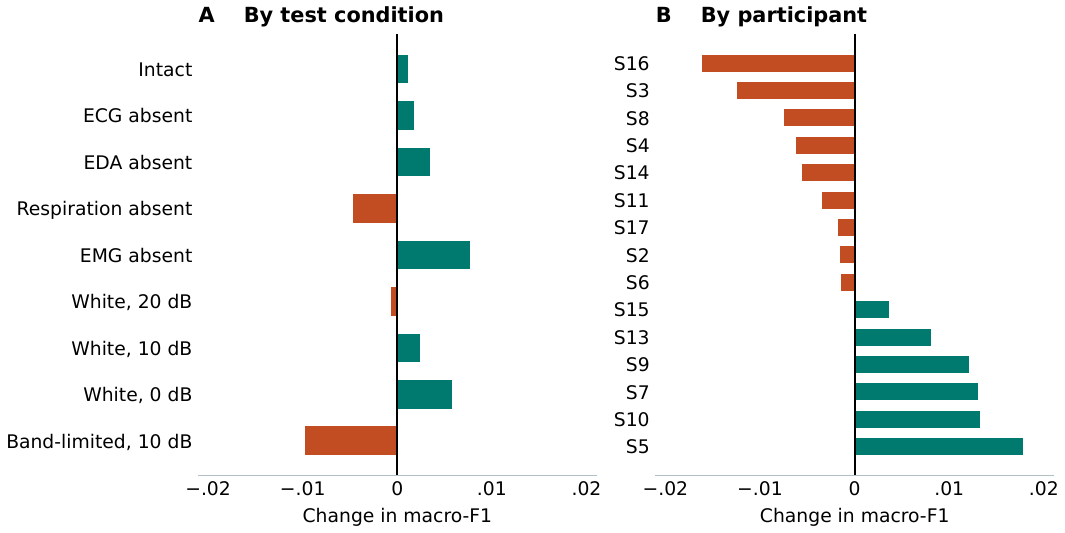}
\caption{Cross-fitted gate minus equal fusion. Panel A averages over participants. Panel B averages over nine conditions and orders the 15 participants by change. Positive values favor the gate.}\label{fig:effects}
\end{figure}

The largest observed gain over equal fusion came with EMG absent. The largest decline occurred under band-limited noise (Table~\ref{tab:out}). Removing respiration led to the lowest score among single-channel failures for both methods. Figure~\ref{fig:effects} shows that individual differences exceeded the overall mean difference in both directions.

\subsection{A worked example from the held-out stress phase}
\begin{figure}[htbp]
\centering\includegraphics[width=\linewidth]{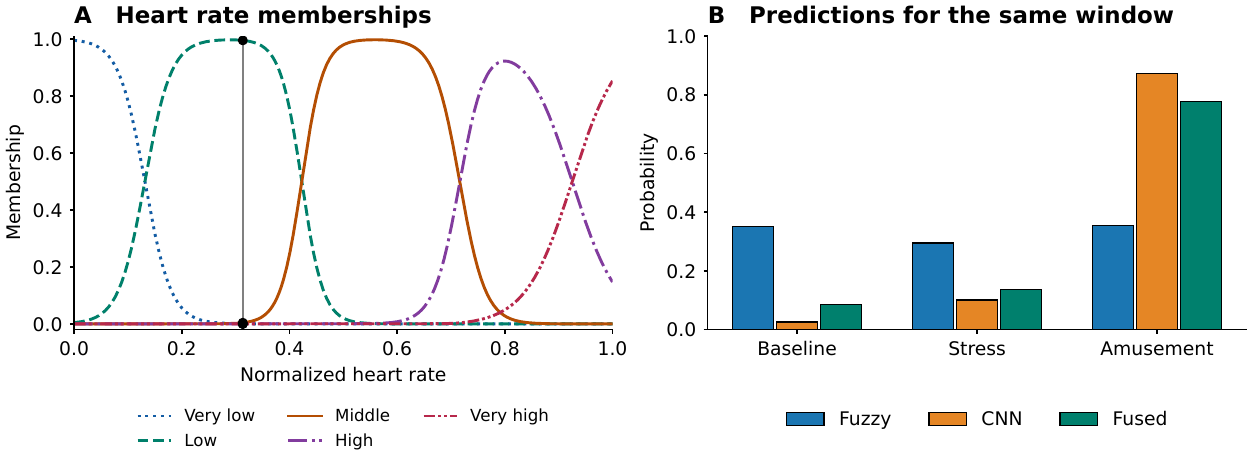}
\caption{Fuzzy encoding and class predictions for the same 30-s window as Figure~\ref{fig:signals}. The vertical line marks the normalized heart rate. Panel B uses all 20 descriptors and four scalograms. The CNN bars represent the logistic head fitted to CNN features.}\label{fig:example}
\end{figure}

For the window in Figure~\ref{fig:signals}, mean heart rate was 81.83 beats/min, median RR was 727.14 ms, EDA had no qualifying residual peaks, respiratory rate was 12.32 breaths/min and EMG median frequency was 74.5 Hz. The training-fold heart rate range placed this observation at $z=.3134$, with membership .9952 in the second state (Figure~\ref{fig:example}A). This state describes relative heart rate within the training range, without assigning a stress label.

The available channels gave $q=1$. Both heads favored amusement, although the fuzzy head was nearly tied between baseline and amusement. The fuzzy weight was .1842. The fused probabilities for baseline, stress and amusement were .0858, .1364 and .7778, respectively (Figure~\ref{fig:example}B). Both branches ranked the true stress label below amusement. Every convex combination therefore retained that error. The example illustrates the distinction between signal quality and predictive accuracy.

\subsection{How much could the gate change?}
Equation~\eqref{eq:cert} certified 8,019 of 9,540 decisions (84.06\%) at a strict numerical tolerance of $10^{-9}$. Evaluating both endpoints independently gave the same set of invariant winners. No certified decision changed. The fitted rule altered 210 of the remaining 1,521 decisions (13.81\%). Of those 210, it corrected 97 errors, introduced 81 and exchanged one incorrect label for another in 32 cases. These pooled counts give a net gain of 16 correct predictions. Participant-level \Fone{} also accounts for class-specific errors and participant weighting.

\begin{figure}[htbp]
\centering\includegraphics[width=.98\linewidth]{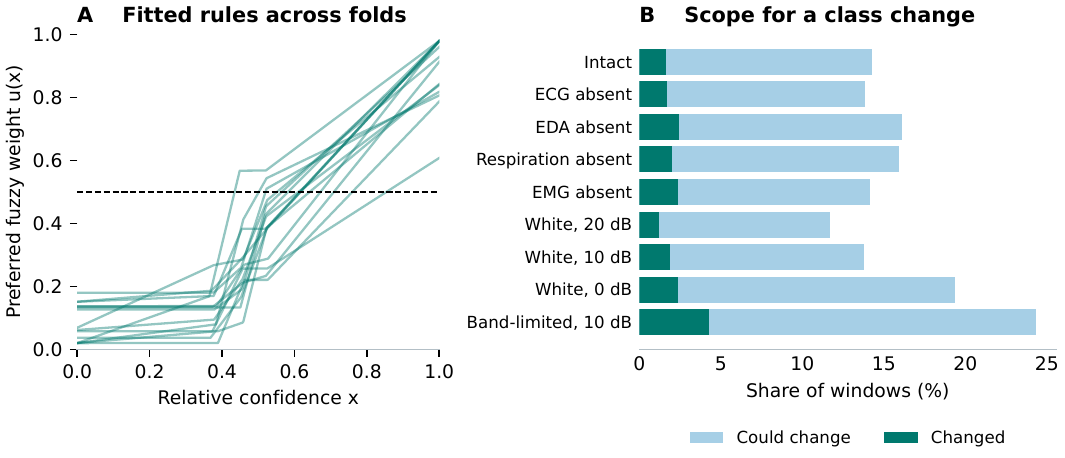}
\caption{Each curve in A is the preferred fuzzy weight before attenuation, fitted without one outer participant. Panel B shows the percentage of windows for which a feasible weight could change the class and the smaller percentage changed by the actual fitted rule. Each condition contains 1,060 windows.}\label{fig:rules}
\end{figure}

The mean weight on the fuzzy branch was .428, with observed values between .085 and .723. The maximum fitted slope $L_u$ was 4.785 or less. Figure~\ref{fig:rules} illustrates why a large range of preferred weights can coexist with few changes. Under band-limited noise, 258 decisions could change and 45 did. Fifteen were corrected and 19 new errors arose. Under 0 dB white noise the gate corrected 15 and introduced five errors.

\subsection{Ablations and selective predictions}
The quality-free variant had the highest observed nine-condition score among the variants in Table~\ref{tab:out}. Compared with that variant, the full model changed only 24 decisions, correcting three errors and introducing 18. Across the four single-sensor removals the two variants differed on one of 4,240 cases. Relative to the gate without disagreement, the full gate corrected 38 and introduced 52 errors. Training the gate on intact examples alone yielded .63369. Table~\ref{tab:tests} reports paired uncertainty.

\begin{table}[htbp]
\centering\small
\caption{Paired contrasts on WESAD. Differences subtract the comparator from the cross-fitted gate. Positive values favor the gate for \Fone{}. Negative values favor it for retained error. Intervals are pointwise and $p$ values are unadjusted.}\label{tab:tests}
\begin{tabular}{@{}lrrr@{}}\toprule
Comparator & Difference & 95\% interval & $p$\\\midrule
\multicolumn{4}{@{}l}{\textit{Nine-condition mean macro-F1}}\\
Equal fusion & .00078 & $[-.00401,.00570]$ & .7654\\
Joint feature head & .00486 & $[-.00663,.01731]$ & .4551\\
Without disagreement & $-.00080$ & $[-.00484,.00289]$ & .7159\\
Without quality & $-.00186$ & $[-.00453,.00015]$ & .1289\\
Intact training only & $-.00050$ & $[-.00523,.00474]$ & .8563\\
Original gate & .00070 & $[-.00576,.00726]$ & .8448\\\midrule
\multicolumn{4}{@{}l}{\textit{Eight matched conditions, excluding band-limited noise}}\\
Fixed membership average & .00242 & $[-.01136,.01613]$ & .7440\\\midrule
\multicolumn{4}{@{}l}{\textit{Retained error at 80.47\% mean coverage}}\\
Equal fusion & $-.00120$ & $[-.00627,.00355]$ & .6575\\
Joint feature head & .00289 & $[-.01080,.01670]$ & .6933\\\bottomrule
\end{tabular}
\end{table}

At matched coverage, retained errors were 21.07\% for the gate, 21.19\% for averaging and 20.78\% for the joint feature head. At the fixed .60 cutoff the gate retained 51.91\% overall, comprising 50.47\% of baseline, 62.12\% of stress and 37.82\% of amusement windows. The gate rejected all 1,060 simultaneous freezes. Retained accuracy is undefined at zero coverage.

\subsection{Which sensors, descriptors and gate parameters mattered?}
Removing respiration reduced mean macro-F1 by .1090 (95\% interval .0589--.1615), followed by EDA (.0737), EMG (.0477) and ECG (.0088). The intervals for EMG and ECG crossed zero. Removing an entire sensor also removes its visual information, so these losses cannot be recovered by summing individual descriptor scores.

\begin{figure}[htbp]
\centering\includegraphics[width=\linewidth]{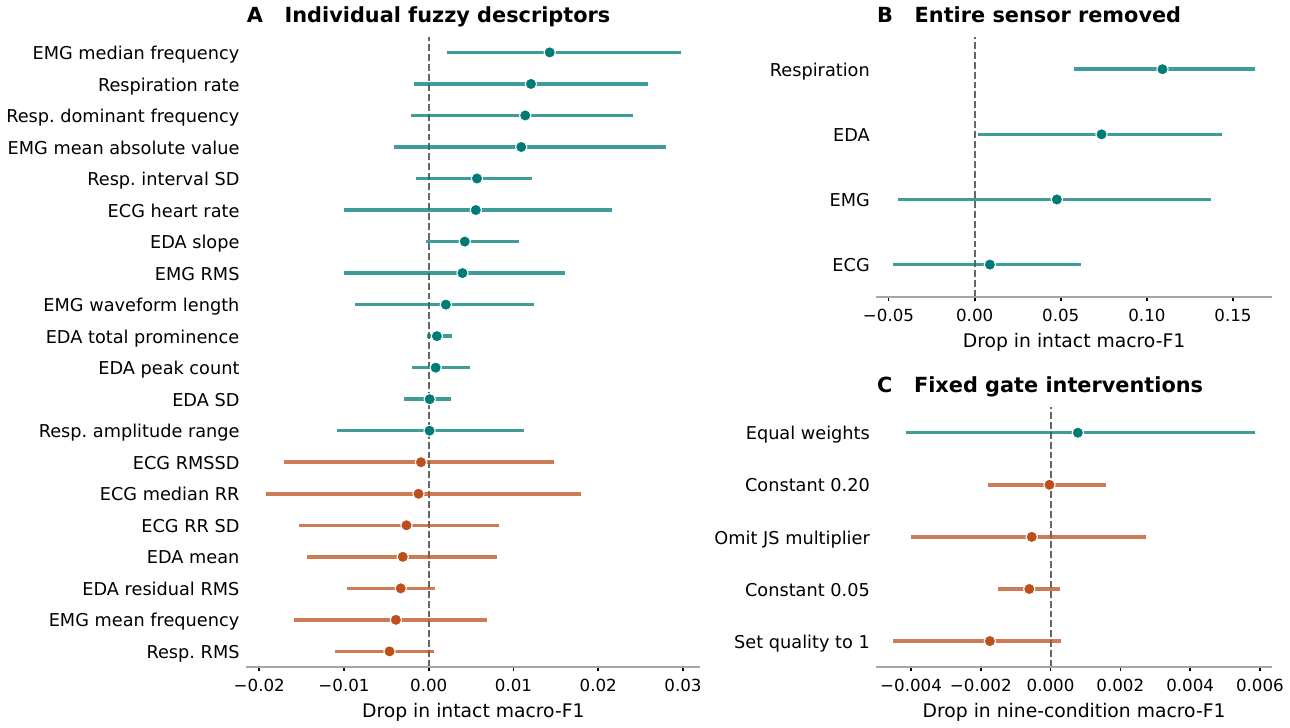}
\caption{Conditional importance on 15 held-out WESAD participants. A masks one descriptor in the fuzzy branch. B removes an entire channel. C varies a gate input or its disagreement constant without refitting. Dots are paired mean drops with 95\% bootstrap intervals. Each panel has its own scale. Positive values favor the original model. RMS denotes root mean square and RMSSD denotes the root mean square of successive differences.}\label{fig:importance}
\end{figure}

The largest observed single-descriptor drop came from masking EMG median frequency (.0143, interval .0024--.0295). Respiration rate (.0121), dominant respiratory frequency (.0114) and EMG mean absolute value (.0109) followed. Their intervals overlapped substantially (Figure~\ref{fig:importance}). Masking median RR changed 37 labels but slightly increased mean macro-F1. A high number of changed decisions alone does not imply that a feature improves performance.

Setting quality to one changed 23 of 9,540 decisions. Omitting the disagreement multiplier changed 110. The respective macro-F1 drops were $-.00174$ and $-.00054$. Halving or doubling the disagreement constant changed 32 and 25 decisions, respectively. All five gate sensitivity intervals included zero. The observed sensitivity to losing respiration was much larger than the response to either change in the disagreement constant.

\section{External stress-phase validation on \QoL}
\subsection{Agreement between datasets}
The external question was whether a binary ECG--EDA model trained on WESAD could distinguish the two recorded phases of a new participant in \QoL. We used 47 complete pairs for the primary comparison and all 66 people to examine coverage. The target recordings were collected after each task, whereas the WESAD windows came from the labeled task periods. The target has neither the respiration nor the EMG input required for independent evaluation of the four-channel model.

\begin{figure}[htbp]
\centering\includegraphics[width=\linewidth]{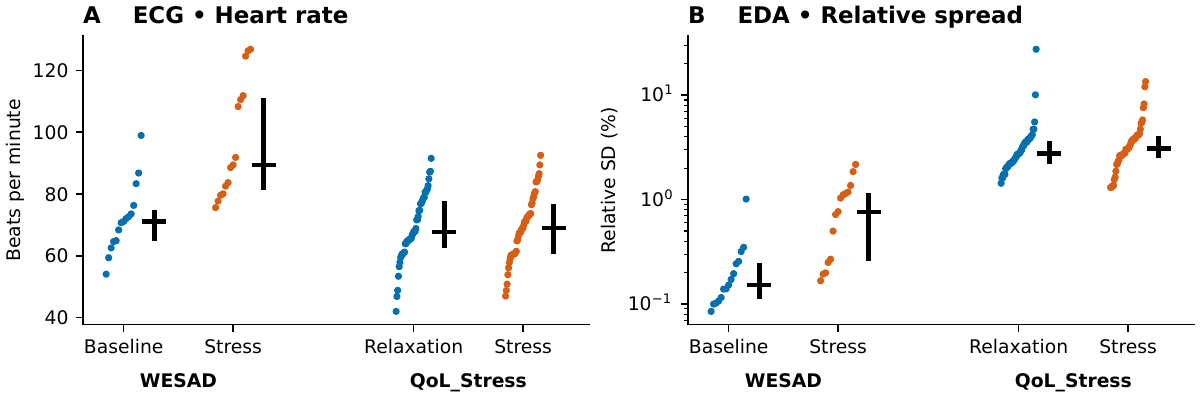}
\caption{Participant summaries for the binary task. Each point represents the median of eligible windows for one WESAD participant or one phase record for a paired \QoL{} participant. Points are offset by rank for readability. Black bars show the interquartile range and median. EDA spread is the standard deviation of the six median-normalized values, expressed as a percentage on a logarithmic axis.}\label{fig:transfer}
\end{figure}

Figure~\ref{fig:transfer} compares two of the six harmonized descriptors. Median participant heart rates in WESAD were 71.1 and 89.4 beats/min for baseline and stress. In \QoL{} the corresponding relaxation and stress medians were 67.8 and 69.1. Relative EDA spread was higher in both target phases. These descriptive differences are compatible with measurement and protocol differences. They do not identify the cause of the transfer loss.

\subsection{Held-out source and external results}
Table~\ref{tab:external} compares four models on the matched samples. The binary adaptation achieved 86.17\% mean balanced accuracy on WESAD and 55.32\% on complete target pairs (95\% interval 50.00--60.64\%). The estimated decline was 30.85 percentage points (20.69--39.90), conditional on the fitted models. We independently resampled source and target participants for the gap. This contrast combines differences in hardware, acquisition and experimental conditions.

The gate identified 42 of 47 stress phases and 10 of 47 relaxation phases. It predicted stress twice for 36 participants and relaxation twice for four. Only six pairs were correctly distinguished and one was reversed. Equal fusion reached 52.13\% balanced accuracy. Three stress decisions improved and the other 91 predictions stayed unchanged ($p=.25$). The gate's AUROC was .4799 versus .5328 for averaging, and its Brier score was worse (.3442 versus .2670). No external comparison survived adjustment. Allowing a single sensor yielded 131 predictions among 132 records and 50.63\% balanced accuracy among the scored records.

\begin{table}[htbp]
\centering\small
\caption{Binary classification using WESAD as the source and \QoL{} as the external cohort. Balanced accuracy (BA) uses equal weight for the two phases. All external models were evaluated on the same 94 records.}\label{tab:external}
\begin{tabular}{@{}lrrrr@{}}\toprule
& WESAD & \multicolumn{3}{c}{\QoL{} complete pairs}\\
\cmidrule(l){3-5}
Method & BA & BA & Macro-F1 & AUROC\\\midrule
ECG logistic regression & .7827 & .5213 & .4629 & .5930\\
Joint fuzzy features & .8449 & .5319 & .4615 & .5333\\
Equal fuzzy average & .8622 & .5213 & .4709 & .5328\\
Conditional gate & .8617 & .5532 & .4946 & .4799\\\bottomrule
\end{tabular}
\end{table}

\subsection{Why sensitivity alone is misleading}
\begin{figure}[htbp]
\centering\includegraphics[width=\linewidth]{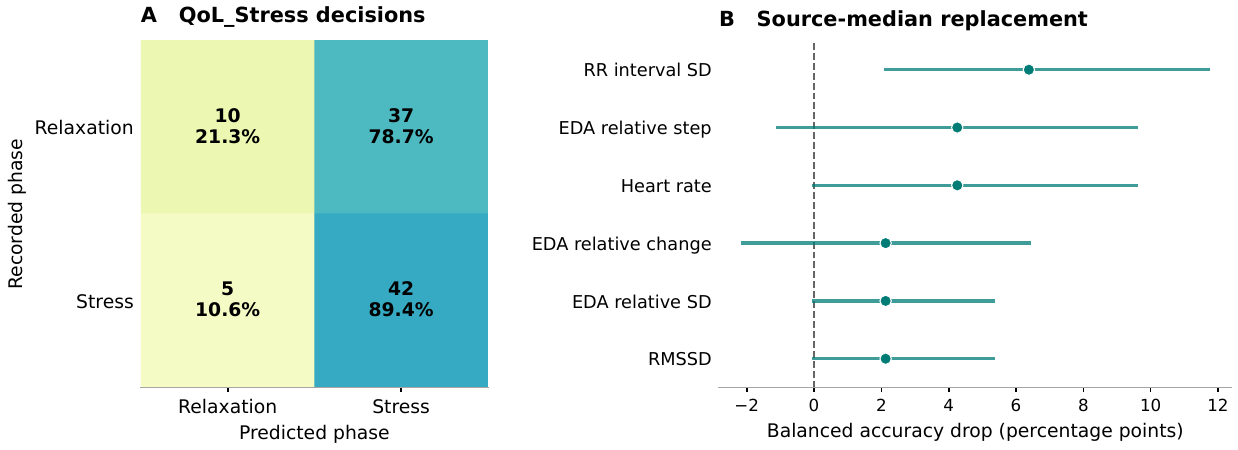}
\caption{External evaluation of the binary model. A shows counts and percentages within each recorded phase. B shows the change in balanced accuracy after replacing a single descriptor by its source median, with pointwise 95\% participant bootstrap intervals. Here EDA relative step is the mean absolute successive change after median normalization.}\label{fig:validation}
\end{figure}

The model detected 89.36\% of stress phases, but correctly recognized only 21.28\% of relaxation phases (Figure~\ref{fig:validation}A). It assigned the stress label to 79 of the 94 records. A classifier that predicts stress in both phases would attain 100\% sensitivity and 50\% balanced accuracy on these pairs. With a two-sided exact comparison against 50\% balanced accuracy, the observed six correctly ordered label pairs and one reversed pair gave $p=.125$.

Replacing the RR interval standard deviation gave the largest observed drop in balanced accuracy, 6.38 percentage points (95\% interval 2.13--11.70). This came from six changed classifications. Replacing the EDA relative step changed 76 classifications but reduced balanced accuracy by only 4.26 points. Many changes therefore offset one another. These rankings describe a model with weak external discrimination and should not be interpreted as validated stress biomarkers.

\section{Discussion}
\subsection{Two limits on adaptive weighting}
The first limit is geometric. The weight range shrinks as quality or disagreement declines. If the lead of the top class exceeds the largest possible shift against every competitor, further optimization of the five consequents cannot change the label. The bound locates these cases directly from the branch distributions. On this dataset, it ruled out any class change in more than four out of five cases. The same predictions can still differ in probability calibration.

The second limit is informational. For the remaining cases, the rule must choose which representation to favor. Both branches use the same sensors. A disturbance may increase the apparent confidence of a wrong predictor. A shared reliability score gives no branch-specific indication of this failure. The adverse balance of corrections under band-limited noise illustrates why disagreement alone provides incomplete evidence for choosing a class.

\subsection{What cross-fitting changed}
Cross-fitting reduced the pooled number of changes relative to equal fusion from 363 to 210. It also reduced the net gain in correct classifications from 29 to 16, while average \Fone{} increased slightly relative to the original gate. Different participant weights and the nonlinear dependence of F1 on class errors account for why these summaries can move in different directions. Refitting on out-of-fold predictions removes an avoidable source of training optimism. It provides no guarantee of superior classification.

A sensor-removal mask switches off the affected input in both branches. The quality score averages the remaining signals. High quality can therefore coexist with the loss of an informative channel. This design helps explain why the ablation without quality nearly reproduces the gate's single-removal decisions. The observed coverage difference between stress and amusement also cautions against reporting selective accuracy without class-specific retention.

\subsection{Implications for automated sensor monitoring}
Sensor quality and the cost of losing a sensor answer different questions. In a three-tank control system, Fatima and Ahsan used network centrality to identify sensors, actuators and controllers occupying important positions in the process network \cite{ahsan}. A wearable monitor could similarly prioritize checks on channels whose loss most affects classification. For example, with the cross-fitted gate, removing respiration reduced mean macro-F1 from .6976 to .5886, whereas removing ECG reduced it to .6888. These differences measure sensitivity to channel removal in WESAD. They do not measure network centrality. A prospective test could compare a quality-only alert policy with one that also uses channel importance estimated from training participants, tracking missed faults and unnecessary alerts. We did not evaluate a closed-loop controller.

\subsection{Scope and limitations}
Fifteen participants limit precision. Participant bootstrap intervals condition on fitted outputs and omit variability from retraining. Shared folds, repeated analysis of WESAD, one neural seed and one set of noise draws further limit inference. Perturbations were synthetic and applied after filtering. Exact freezes in particular favor rules based on repeated samples. The combination of nine conditions gives each condition equal importance, with no claim that these frequencies match field use.

The comparison does not reproduce all recent sensor-level methods under identical splits. The ablations refit the remaining parameters, so they do not measure the isolated effect of permuting quality within a fixed gate. The margin test characterizes a constrained two-branch mixture. It cannot certify other fusion architectures. Its empirical evaluation used the same predictions that motivated the analysis.

The external task uses separate scans in fixed phase order. Timing can affect the features. Among 43 complete pairs without clock reversals, replacing the first EDA segment with the last reduced balanced accuracy from 56.98\% to 51.16\%. This exploratory comparison cannot separate sensor settling, physiological change and order effects. The binary adaptation changed the number of classes, input signals, representation and quality definition. Independent validation of the four-channel visual model remains open.

\section{Conclusion}
A cross-fitted conditional gate changed 2.20\% of pooled predictions relative to equal fusion. A margin bound established that 84.06\% of cases were invariant under every permitted choice of gate consequents. The remaining cases offered room for changing a label, but the fitted gate produced no statistically detectable average improvement. For these data, equal fusion is a reasonable reference for deployment-oriented research. Future comparisons should report both the fraction of decisions that a mechanism can change and the balance of errors it corrects and introduces.

\section*{Data, code and ethics}
This secondary analysis used existing WESAD and \QoL{} research records \cite{schmidt,uci,qol}. No new participants were recruited or contacted for this analysis. Dataset documentation describes the original collection protocols. Access and reuse are governed by the respective repositories. The computational analysis used Python, NumPy, SciPy, scikit-learn and PyTorch.

\end{document}